\documentclass{article}
\usepackage{mathptmx}
\usepackage{amsmath,graphicx,booktabs,url}
\usepackage{tikz}
\usepackage{microtype}
\usetikzlibrary{arrows.meta,positioning,fit}
\IfFileExists{spconf.sty}{\usepackage{spconf}}{%
  \usepackage[top=0.75in,bottom=1in,left=0.75in,right=0.75in,columnsep=0.25in]{geometry}\twocolumn
  \providecommand{\ninept}{\small}\setlength{\parindent}{1em}
  \newenvironment{keywords}{\par\noindent\textbf{Index Terms}---\ignorespaces}{\par}
  \newcommand{\fallbackname}{}
  \newcommand{\fallbackaddress}{}
  \newcommand{\name}[1]{\renewcommand{\fallbackname}{##1}}
  \newcommand{\address}[1]{\renewcommand{\fallbackaddress}{##1}}
  \let\origmaketitle\maketitle
  \renewcommand{\maketitle}{%
    \author{\fallbackname\\[0.5em]%
    \parbox{0.9\textwidth}{\centering\small\itshape\fallbackaddress}}%
    \origmaketitle}
}
\date{}
\title{One Cosine, Five Views: Diverse Two-Tower Ensembles for Face--voice Association across Languages and Gender}
\name{Mahi Woaliu Hasan$^{1}$, Shahira Alima$^{1}$, Mahmuda Rahaman$^{1}$, Zaina Rahman$^{1}$,\\
Md.~Adib Raian$^{1}$, Safwan Salehin$^{1}$, Suhita Islam Aurthi$^{1}$, Mehrab Hossen Sakal$^{1}$}
\address{$^{1}$Department of Computer Science and Engineering\\
Khulna University of Engineering \& Technology\\
Contact: woaliuhasan7@gmail.com}

\begin{document}\ninept\emergencystretch=1em
\maketitle

\begin{abstract}
We present Team Novaminds' \textbf{F}ace--voice Association across \textbf{LA}nguages and \textbf{G}ender (FLAG) 2027 Challenge
submission (CodaBench user \texttt{woaliuhasan}): a uniformly weighted ensemble of five two-tower face--voice models reaching 18.90\% overall EER, a 46\% relative reduction over the 35.32\% FOP baseline. Members 1--3 and 5 train compact MLPs with a multi-positive cross-modal contrastive loss over frozen encoders, first on Bengali-filtered VoxCeleb2 and then on the 70 English FLAG identities; member~4 fine-tunes its backbones jointly. Every trial is scored independently by raw cosine similarity, without normalisation or evaluation-set statistics. Our central finding is negative: under 7-fold identity-level cross-validation, encoder diversity lowers EER by 3.07 points when impostors may differ in gender, while gender-constrained EER stays within 33.34--33.69\% across all VGGFace2-based configurations. With cross-gender trials removed, English and Bengali EER nearly match (23.08\% vs.\ 23.18\%), suggesting that the apparent cross-lingual gap is driven largely by gender cues rather than by language. Code is public at\\
{\footnotesize\url{https://github.com/woaliuhasan7/flag2027-code-novaminds}}.
\end{abstract}


\section{Introduction}
FLAG 2027 evaluates face--voice verification on English and Bengali trial lists under no-gender and gender-constrained protocols \cite{flagplan}. Prior work learns audio--visual mappings \cite{nawaz19,nawaz21} with single-branch \cite{saeed23}, gated-fusion \cite{hannan25} and class-separation \cite{moscati26} models, and the FAME 2024 and 2026 challenges made the task multilingual \cite{fame24,fame26}. Earlier FAME-challenge systems pair frozen encoders and lean on age and gender cues \cite{simic}; the gender-constrained protocol removes that shortcut, and published systems stay weakest there: the FOP baseline scores 29.10\% EER on standard English but 39.90\% on gender-constrained Bengali \cite{flagplan}.

We adopt three constraints by construction, so that each score means what it appears to mean: no Bengali speech enters any training or adaptation stage; no score is normalised against a cohort or any evaluation-set statistic; and every trial is scored independently.

\section{Methodology}
\begin{figure}[t]\centering
\includegraphics[width=0.88\columnwidth]{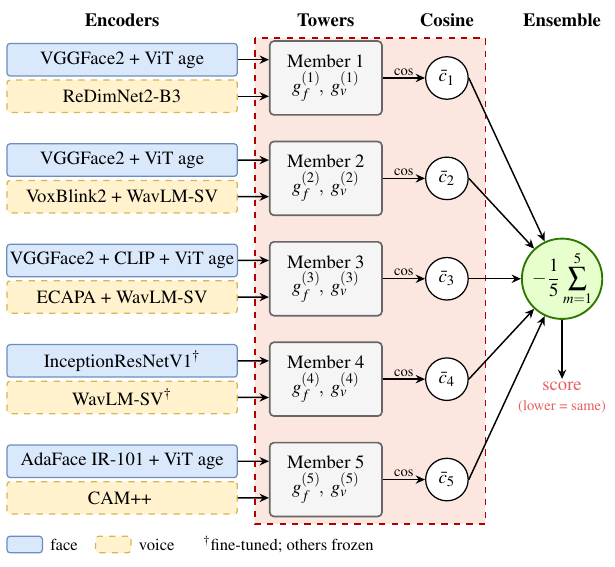}
\caption{System overview. Each member pairs a face encoder (solid) and a voice encoder (dashed) with MLP towers $g_f^{(m)},g_v^{(m)}$; $\bar{c}_m$ is their cosine similarity averaged over three seeds. Flip augmentation applies to members 1--3 at evaluation.}\label{fig:arch}
\end{figure}

\noindent\textbf{Overview.} Figure~\ref{fig:arch} illustrates the pipeline. The final score for a trial is $-\tfrac{1}{5}\sum_{m=1}^{5} \bar{c}_m$, where $\bar{c}_m$ is the cosine similarity between the face- and voice-tower outputs of member $m$, averaged over three training seeds (lower indicates a same-identity pair). All five members carry equal weight.

\begin{table*}[t]\centering\footnotesize
\setlength{\tabcolsep}{6pt}
\caption{System members, encoders, and original pretraining datasets.}\label{tab:members}
\begin{tabular}{@{}cllll@{}}\toprule
\# & Face encoder & Face pretraining & Voice encoder & Voice pretraining\\\midrule
1 & VGGFace2 IRv1 & VGGFace2 & ReDimNet2-B3 & VoxCeleb2\\
2 & VGGFace2 IRv1 & VGGFace2 & VoxBlink2-RN100 + WavLM & VB2+VC2 / LS+VP+GS\\
3 & VGGFace2 IRv1 + CLIP & VGGFace2 / 400M pairs & ECAPA-TDNN + WavLM & VC1+2 / LS+VP+GS\\
4 & IRv1 (fine-tuned) & VGGFace2 $\to$ VC2+FLAG & WavLM-SV (fine-tuned) & LS+VP+GS $\to$ VC2+FLAG\\
5 & AdaFace IR-101 & WebFace12M & CAM++ & VoxCeleb2\\\bottomrule
\end{tabular}
\par\vspace{3pt}\scriptsize
VC: VoxCeleb; VB2: VoxBlink2; LS: LibriSpeech; VP: VoxPopuli; GS: GigaSpeech. The ViT age estimator (members 1--3, 5) was pretrained on IMDB-WIKI and UTKFace.
\end{table*}

\noindent\textbf{Members and encoders.} Table~\ref{tab:members} lists the five members; every backbone is public and frozen except in member~4. Face encoders are VGGFace2 InceptionResNetV1 (IRv1) \cite{vggface2}, CLIP ViT-B/16 \cite{clip} and AdaFace IR-101 \cite{adaface}; voice encoders are ReDimNet2-B3\footnote{\url{https://github.com/PalabraAI/redimnet2}}, VoxBlink2 SimAM-ResNet100 \cite{voxblink2}, ECAPA-TDNN \cite{ecapa}, CAM++ \cite{campp} and WavLM-base-plus-SV \cite{wavlm}. Member~4 (``xj0'') fine-tunes IRv1 and WavLM-SV jointly with an $N$-way cross-modal loss and multi-clip query pooling, averaging three runs into one member. Face towers in members 1--3 and 5 also take frozen ViT age features. Predicted gender only shapes training batches and is never an input.

\noindent\textbf{Towers and objective.} Each tower is a 256--256--128 MLP with an $\ell_2$-normalized output, trained with a cross-modal multi-positive supervised contrastive loss ($\tau = 0.1$)~\cite{supcon}, a batch-hard margin term (margin 0.2, weight 0.5) and an auxiliary training-only age head.

\noindent\textbf{Flip augmentation.} For members 1--3, the stored VGGFace2 embedding $\mathbf{e}$ of an evaluation face becomes $\ell_2(\mathbf{e}+\ell_2(\mathbf{e}_{\text{mirror}}))$, with $\mathbf{e}_{\text{mirror}}$ extracted from the horizontally mirrored crop. It depends solely on the current trial image.

\section{Data and Training}
\noindent\textbf{Stage~A (VoxCeleb2).} Towers for members 1--3 and 5 are pretrained for 12 epochs at learning rate $10^{-3}$ on the VoxCeleb2 development set \cite{vox2}, after removing Bengali-speaking identities with VoxLingua107 language-ID filtering \cite{voxlingua}. Member~4 instead fine-tunes its encoders jointly on that Bengali-filtered split together with the English FLAG training set.

\noindent\textbf{Stage~B (FLAG).} Towers are adapted on all 70 English FLAG identities for 15 epochs with AdamW (learning rate $10^{-4}$, 3-epoch warm-up, cosine decay, weight decay $10^{-4}$), Gaussian feature noise ($\sigma=0.02$) and dropout. Both stages draw batches of 64 identities $\times$ 4 instances, half single-gender. No Bengali FLAG data is used, no checkpoint selection is performed, and every configuration runs over three seeds.

\noindent\textbf{Compliance.} Scoring a trial alone gives the same output as batched inference; no normalisation, cohort, clustering or evaluation-set statistic is used. All checkpoints keep their original pretraining (Table~\ref{tab:members}), none of it Bengali.

\section{Experiments}
\noindent\textbf{Validation protocol.} We run 7-fold identity-level cross-validation on the 70 English FLAG identities (10 per fold, three seeds) and report pooled out-of-fold EER (\%) on both English protocols. Member~4's backbones saw 56 of the 70 identities, so any CV score involving it is leaked; it is omitted from Table~\ref{tab:cv} and assessed on a clean 14-identity hold-out.

\begin{table}[t]\centering\small
\caption{Pooled out-of-fold EER (\%), 7-fold identity CV on English (member~4 excluded: leakage).}\label{tab:cv}
\begin{tabular}{lcc}\toprule
Configuration & no-gender & gender\\\midrule
VGGFace2 + ReDimNet2-B3 & 21.90 & 33.60\\
VGGFace2 + CAM++ & 20.17 & 33.69\\
Average of the two & 19.84 & 33.34\\
AdaFace + ReDimNet2-B3 & 33.00 & 36.32\\
AdaFace + CAM++ & 31.39 & 35.60\\\midrule
Members 1--3 & 18.83 & 33.57\\
\quad + flip augmentation & 18.81 & 33.42\\
\quad + flip + AdaFace & 19.09 & 33.34--33.60\\\bottomrule
\end{tabular}
\end{table}

\noindent\textbf{Cross-validation results.} In Table~\ref{tab:cv}, combining voice encoders lowers no-gender EER at each step, from 21.90\% and 20.17\% singly to 19.84\% paired and 18.83\% for members 1--3. Flip augmentation shifts CV EER by at most 0.15 points, and standalone AdaFace towers trail VGGFace2 by over 11 points on no-gender, slightly degrading members 1--3 when added (19.09\% vs.\ 18.81\%). On member~4's clean hold-out, the $N$-way loss and multi-clip query pooling reduced EER by 1.13 points (no-gender) and 1.35 (gender) over plain encoder fine-tuning, which alone yielded nothing.

\begin{table}[t]\centering\footnotesize
\setlength{\tabcolsep}{3.5pt}
\caption{CodaBench evaluation EER (\%). ng = no-gender, g = gender.}\label{tab:lb}
\begin{tabular}{@{}lccccc@{}}\toprule
Submission & ng-En & ng-Bn & g-En & g-Bn & Overall\\\midrule
FOP baseline \cite{flagplan}    & 29.10 & 32.90 & 39.40 & 39.90 & 35.32\\
Members 1--4 (equal wt.)        & 19.39 & 12.22 & 25.96 & 23.74 & 20.33\\
\textbf{Final (1--4+flip+M5)}   & \textbf{17.86} & \textbf{11.47} & \textbf{23.08} & \textbf{23.18} & \textbf{18.90}\\\bottomrule
\end{tabular}
\end{table}

\noindent\textbf{Evaluation results.} The ensemble beats the FOP baseline in every condition, by 16.4 points overall (Table~\ref{tab:lb}). Flip augmentation and member~5 entered the final submission together, taking the leaderboard from 20.33\% to 18.90\%. Our CV shows no reliable gain from either, so we report this 1.43-point gain as leaderboard-selected, not locally validated.

\section{Discussion and Conclusion}
\noindent\textbf{Ensembling helps mainly where gender cues survive.} From one frozen pair to members 1--3, no-gender CV EER drops by 3.07 points (21.90 $\to$ 18.83) but gender-constrained CV EER by only 0.03 (33.60 $\to$ 33.57). Extra frozen encoders thus seem to add mostly redundant demographic cues; the largest within-gender gain came from member~4's joint fine-tuning (1.35 points, separate hold-out).

\noindent\textbf{The cross-lingual gap looks like a gender effect.} The system scores 11.47\% on ng-Bn against 17.86\% on ng-En, yet on the gender-constrained lists the languages differ by only 0.10 points (23.08\% vs.\ 23.18\%). Removing cross-gender trials costs 5.22 points in English but 11.71 in Bengali, so the Bengali advantage may reflect that list's gender composition, which we have not analysed.

\noindent\textbf{Conclusion.} Five two-tower models reach 18.90\% overall EER under single-trial, normalisation-free scoring and without Bengali speech, a 46\% relative reduction over the baseline. Validation supports encoder diversity and joint fine-tuning, but not the leaderboard gain from flip and AdaFace.


\clearpage
\begin{thebibliography}{99}\small
\bibitem{flagplan} Marta Moscati, Swapnil Khandoker, Muhammad Saad Saeed, Shah Nawaz, Fatima Noor, Rohan Kumar Das, Mubashir Noman, Junaid Mir, Muhammad Haroon Yousaf, Khalid Malik, Markus Schedl, ``Face-voice Association across Languages and Gender (FLAG) 2027 Challenge Evaluation Plan,'' arXiv:2609.17913, 2026.
\bibitem{nawaz19} Shah Nawaz, Muhammad Kamran Janjua, Ignazio Gallo, Arif Mahmood, Alessandro Calefati, ``Deep latent space learning for cross-modal mapping of audio and visual signals,'' in \emph{DICTA}, 2019.
\bibitem{nawaz21} Shah Nawaz, Muhammad Saad Saeed, Pietro Morerio, Arif Mahmood, Ignazio Gallo, Muhammad Haroon Yousaf, Alessio Del Bue, ``Cross-modal speaker verification and recognition: A multilingual perspective,'' in \emph{CVPRW}, 2021.
\bibitem{saeed23} Muhammad Saad Saeed, Shah Nawaz, Muhammad Haris Khan, Muhammad Zaigham Zaheer, Karthik Nandakumar, Muhammad Haroon Yousaf, Arif Mahmood, ``Single-branch network for multimodal training,'' in \emph{ICASSP}, 2023.
\bibitem{hannan25} Abdul Hannan, Muhammad Arslan Manzoor, Shah Nawaz, Muhammad Irzam Liaqat, Markus Schedl, Mubashir Noman, ``PAEFF: Precise alignment and enhanced gated feature fusion for face-voice association,'' arXiv:2505.17002, 2025.
\bibitem{moscati26} Marta Moscati, Oleksandr Kats, Mubashir Noman, Muhammad Zaigham Zaheer, Yufang Hou, Markus Schedl, Shah Nawaz, ``Face-voice association with inductive bias for maximum class separation,'' in \emph{ICASSP}, 2026, pp.~11797--11801.
\bibitem{fame24} Muhammad Saad Saeed, Shah Nawaz, Marta Moscati, Rohan Kumar Das, Muhammad Salman Tahir, Muhammad Zaigham Zaheer, Muhammad Irzam Liaqat, Muhammad Haris Khan, Karthik Nandakumar, Muhammad Haroon Yousaf, Markus Schedl, ``A synopsis of FAME 2024 challenge: Associating faces with voices in multilingual environments,'' in \emph{ACM Multimedia}, 2024, pp.~11333--11334.
\bibitem{fame26} Marta Moscati, Ahmed Abdullah, Muhammad Saad Saeed, Shah Nawaz, Rohan Kumar Das, Muhammad Zaigham Zaheer, Junaid Mir, Muhammad Haroon Yousaf, Khalid Mahmood Malik, Markus Schedl, ``Linking faces and voices across languages: Insights from the FAME 2026 challenge,'' in \emph{ICASSP}, 2026, pp.~21793--21795.
\bibitem{simic} Christopher Simic, Korbinian Riedhammer, Tobias Bocklet, ``Shared multi-modal embedding space for face-voice association,'' arXiv:2512.04814, 2025.
\bibitem{vggface2} Qiong Cao, Li Shen, Weidi Xie, Omkar M. Parkhi, Andrew Zisserman, ``VGGFace2: A dataset for recognising faces across pose and age,'' in \emph{FG}, 2018.
\bibitem{clip} Alec Radford, Jong Wook Kim, Chris Hallacy, Aditya Ramesh, Gabriel Goh, Sandhini Agarwal, Girish Sastry, Amanda Askell, Pamela Mishkin, Jack Clark, Gretchen Krueger, Ilya Sutskever, ``Learning transferable visual models from natural language supervision,'' in \emph{ICML}, 2021.
\bibitem{adaface} Minchul Kim, Anil K. Jain, Xiaoming Liu, ``AdaFace: Quality adaptive margin for face recognition,'' in \emph{CVPR}, 2022.
\bibitem{voxblink2} Yuke Lin, Ming Cheng, Fulin Zhang, Yingying Gao, Shilei Zhang, Ming Li, ``VoxBlink2: A 100K+ speaker recognition corpus and the open-set speaker-identification benchmark,'' in \emph{Interspeech}, 2024.
\bibitem{wavlm} Sanyuan Chen, Chengyi Wang, Zhengyang Chen, Yu Wu, Shujie Liu, Zhuo Chen, Jinyu Li, Naoyuki Kanda, Takuya Yoshioka, Xiong Xiao, Jian Wu, Long Zhou, Shuo Ren, Yanmin Qian, Yao Qian, Jian Wu, Michael Zeng, Xiangzhan Yu, Furu Wei, ``WavLM: Large-scale self-supervised pre-training for full stack speech processing,'' \emph{IEEE JSTSP}, vol.~16, no.~6, pp.~1505--1518, 2022.
\bibitem{ecapa} Brecht Desplanques, Jenthe Thienpondt, Kris Demuynck, ``ECAPA-TDNN: Emphasized channel attention, propagation and aggregation in TDNN based speaker verification,'' in \emph{Interspeech}, 2020.
\bibitem{campp} Hui Wang, Siqi Zheng, Yafeng Chen, Luyao Cheng, Qian Chen, ``CAM++: A fast and efficient network for speaker verification using context-aware masking,'' in \emph{Interspeech}, 2023.
\bibitem{supcon} Prannay Khosla, Piotr Teterwak, Chen Wang, Aaron Sarna, Yonglong Tian, Phillip Isola, Aaron Maschinot, Ce Liu, Dilip Krishnan, ``Supervised contrastive learning,'' in \emph{NeurIPS}, 2020.
\bibitem{vox2} Joon Son Chung, Arsha Nagrani, Andrew Zisserman, ``VoxCeleb2: Deep speaker recognition,'' in \emph{Interspeech}, 2018.
\bibitem{voxlingua} Jörgen Valk, Tanel Alumäe, ``VoxLingua107: A dataset for spoken language recognition,'' in \emph{SLT}, 2021.
\end{thebibliography}
\end{document}